\documentclass[letterpaper]{article}
\usepackage{aaai25}
\nocopyright  % the copyright notice is required for the camera-ready only
\usepackage{fontspec}
\usepackage[hyphens]{url}
\usepackage{graphicx}
\usepackage{amsmath,amssymb}
\usepackage{booktabs}
\usepackage{microtype}
\usepackage{tikz}
\usetikzlibrary{arrows.meta,positioning}
\usepackage{algorithm}
\usepackage[noend]{algpseudocode}
\usepackage{float}
\title{Mixed Canonical League Play for Skat: A Network-Agnostic
  Policy Framework with a Search Player as Teacher, Examiner,
  and Benchmark}
\author{Stefan Edelkamp, Marcel Petr\'a\v{n}}
\affiliations{Department of Theoretical Computer Science and
Mathematical Logic, Faculty of Mathematics and Physics, Charles
University, Prague, Czech Republic}

\date{arXiv draft}

\begin{document}
\maketitle

\begin{abstract}
We train a neural Skat card-play policy in C++ with proximal policy
optimization. In this mixed implementation, a small network handles
only card play, while the existing \emph{Fox} player supplies auction,
game selection, and skat putting. Behavioral cloning on 27 million
decisions from recorded Fox games provides supervised initialization.
League training samples current self-play, Fox, and frozen snapshots,
with periodic Fox examinations measuring progress. The environment relabels every suit game as the
canonical clubs game and sorts non-trump suits lexicographically. On current runs, the policy surpasses its Fox
teacher in internal examinations, outscores the Fox in fixed-deal
head-to-head play, and wins the paired aggregate Seeger against
full-search Fox, outperforming its behavioral-cloning anchor on
external evaluation meters with Fox as benchmark opponent.
\end{abstract}

\section{Introduction}
\begin{figure*}[t]
\centering
\includegraphics[width=\textwidth]{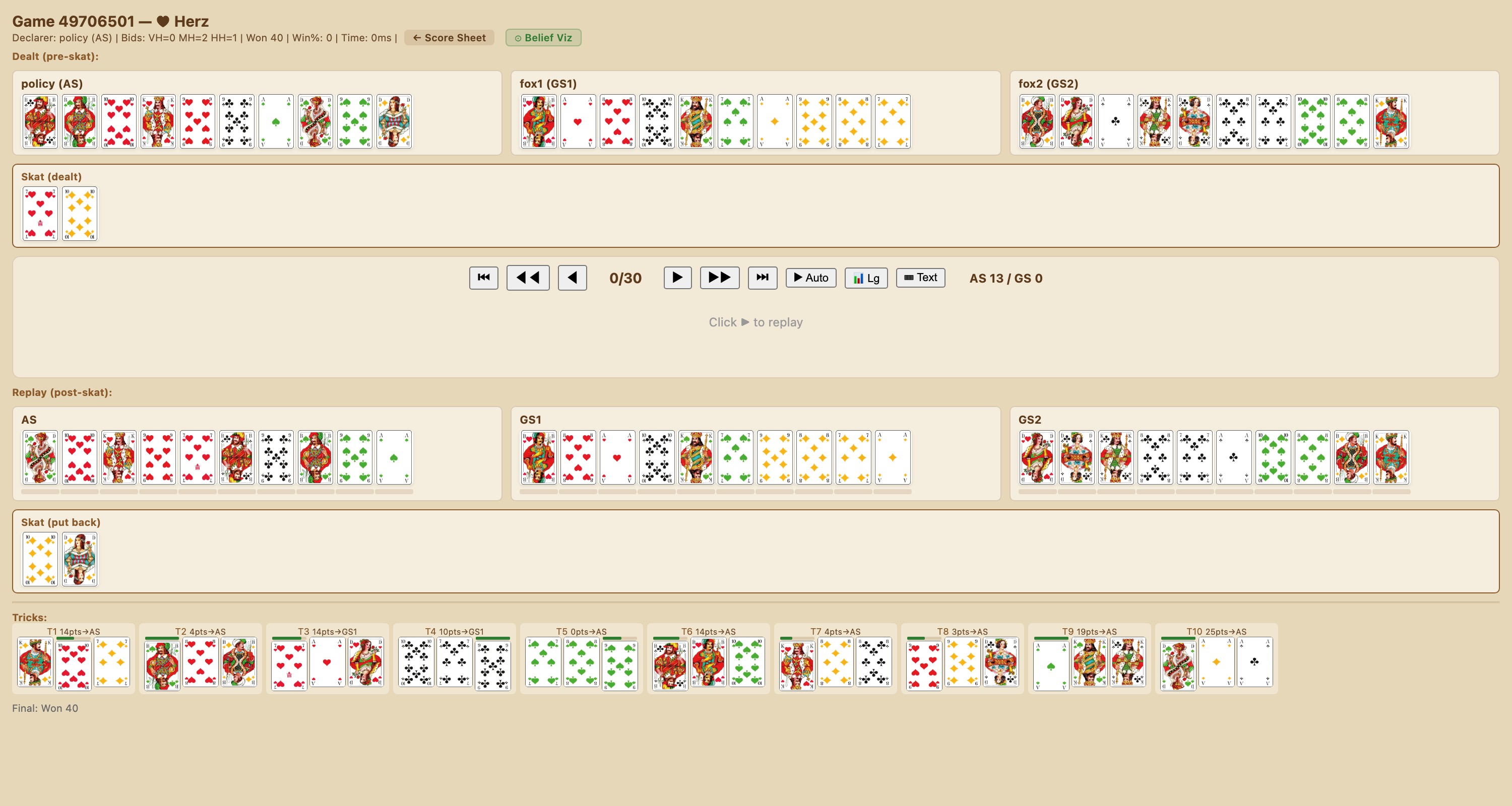}
\caption{A Skat game (interactive replay with policy confidence based
on the action probability distribution).}
\label{fig:replay}
\end{figure*}

Skat (see Figure~\ref{fig:replay}) is a three-player trick-taking
card game played with 32 cards.
Each player receives ten cards, and the remaining two form the hidden
\emph{skat}. An auction determines the declarer, who chooses a suit,
grand, or null game before ten tricks are played. The declarer wins a
suit or grand game by taking at least 61 of the 120 card points, and a
null game by taking no tricks. Players act on their own cards and the
public play history, without complete knowledge of the other cards.

Skat is therefore an extensive-form game with imperfect information,
\[
G=\langle N,H,Z,P,A,\{\mathcal I_i\}_{i\in N},\sigma_c,
\{u_i\}_{i\in N}\rangle,
\]
where $N$ is the set of players, $H$ the histories, $Z\subseteq H$ the
terminal histories, $P$ and $A$ the player and action functions,
$\mathcal I_i$ the information sets, $\sigma_c$ the chance strategy,
and $u_i$ the utility functions. At each decision, a player can
condition only on the information set containing its hand and the
public history, not on the complete deal.

Strong Skat programs traditionally combine expert knowledge, belief
tracking, and ``and-or search'' over this information
structure~\cite{edelkamp2021paranoia}. More recently, transformer
policies trained through self-play have outperformed search-based
players~\cite{skatrl}.

We pursue the learning approach through a \emph{mixed implementation}.
Rather than reimplementing the complete game, we train a network only
for card play and use the existing \emph{Fox} player for the auction, game
selection, and skat putting. The Fox also provides 27 million recorded
decisions for a behavioral-cloning prior, serves as a training opponent
and periodic examiner, and remains the external evaluation benchmark.
The prior gives PPO a strong starting point without requiring lookahead
at inference.

Training deals come from a 50-million-game corpus, with a sampler that
favors uncertain outcomes. The learning procedure uses
field-conditioned advantages, Seeger tournament scoring, and suit
canonicalization. Each training game uses current
self-play, the Fox, or a frozen past policy sampled from the league.
This mix preserves pressure from earlier strategies, while periodic
exams against the Fox provide a consistent measure of progress.

\section{Related Work}
\label{sec:related}
SkaRL~\cite{skatrl} trains a transformer policy on raw play histories
and a few hand-coded features, with rule-based front-ends for bidding
and game selection. Self-play with proximal policy
optimization~\cite{schulman2017ppo} supplies its learning signal.
SkaRL has recently been reported to outperform
state-of-the-art Skat players, including a Fox version that has run
on \url{www.skat-ki.de} for more than three years. The Fox version
used in this paper is more recent and includes latest developments
like Inner- and Outer-Learning~\cite{edelkamp2026inner,edelkamp2025outer}.

Search-based Skat began with the Alberta group's perfect-information
Monte-Carlo sampling (PIMC) players, which reached human-level card
play~\cite{long2010understanding,buro2009improving}. RecPIMC extended
this approach recursively and improved on PIMC in
Skat~\cite{furtak2013recursive}; our Fox engine descends from this
lineage. Kupferschmid and Helmert built a Skat player on Monte-Carlo
simulation~\cite{kupferschmid2006skat}, and Keller and Kupferschmid
considered automatic bidding for Skat~\cite{keller2008bidding}.
Early strategy books include Lasker's study of the
game~\cite{lasker1931skat} and Schubert's probability-based
treatment~\cite{schubert1922skat}. G\"o\ss{}l's textbook gives a modern
mathematical analysis of play~\cite{goessl2018skatfuchs}.

Solinas et al.~\cite{solinas2019improving} used learned move policies
to improve search in trick-based games. Rebstock et
al.~\cite{rebstock2019learning} learned Skat policies from human game
data. More recent hybrids combine learning and search in distinct ways.
Rebstock et al.~\cite{rebstock2024transformer} apply transformer-based
planning in observation space and GO-MCTS with learned observation-space
policies to Skat, Hearts, and The Crew. Solinas et
al.~\cite{solinas2023history} establish when history filtering can
compress imperfect information without loss. Solinas scales tree search
to large belief states~\cite{solinas2026scaling}.

Pluribus~\cite{brown2019pluribus} achieved superhuman six-player
no-limit Texas hold'em by combining counterfactual regret minimization
with limited-lookahead search over an action abstraction.
Suphx~\cite{li2020suphx} combines deep reinforcement learning with
oracle-guiding features for Mahjong. IRumAI's Rummy
learner~\cite{edelkamp2025outer} is our closest methodological
predecessor. It combines PPO with a fixed field of heuristic opponents
and a behavioral-cloning anchor, which proved essential for efficient
learning. Our Skat system differs in two respects. A PFSP
curriculum~\cite{vinyals2019alphastar} with a strong search player
replaces the fixed heuristic field. Behavioral cloning on that search
player's own decisions replaces the heuristic anchor. Pluribus and Suphx
use search players as implicit oracles; our construction makes this
teacher/student relationship explicit.

Fox combines expert knowledge with and-or search and challenged human
supremacy in Skat~\cite{edelkamp2019socs}. Subsequent extensions add
belief refinement and declarative
knowledge~\cite{edelkamp2020belief,edelkamp2026inner}. An external
driver can use its client-pool interface to seat Fox in a game and query
its decisions card by card.

\section{The Fox Player and the Skat Environment}
\label{sec:Fox}
The Fox supplies auction, game selection, and skat putting through its
external interface. Precomputed win-probability tables, generated from
a large database of played games, map jack count, ace count, and seat
position to bidding strength. Two non-forehand players bid against the
forehand in turn, and the winner then bids against the third player.
Game selection evaluates candidates with the same tables and chooses a
game whose base value times its multiplier meets the bid. Skat putting belongs to this decision, so the declarer selects
the game and presses two cards in one step.

Card play combines expert rules, killer moves, and endgame search.
Convention rules cover suit leading, following suit, jack handling, and
standing-card tables. They encode decades of Skat expertise and execute
immediately. Killer moves apply pattern-based filters for sharp tens,
caught jacks, and standing suits. Endgame play uses paranoia and-or
search over belief states~\cite{edelkamp2021paranoia}, activated at a
configurable card threshold. A second, deeper threshold enables
belief-based suggestions. Both thresholds trade strength against speed
at compile time.

Between plays, each player's knowledge base stores possible-hand masks
for both opponents. Follow-suit obligations, blanks, and bidding
constraints refine these masks. Every played card triggers an
issuer-aware belief update for all three players, and the number of
remaining possible worlds determines search depth. Paranoia search
explores the resulting belief tree, with computational cost increasing
with world count and search depth.

Two build configurations trade strength against speed. The
\emph{competitive} build starts light search at card 7, full paranoia at
card 10, and belief suggestions at card 11, with worst-case depth 14.
The \emph{fast} build shifts these thresholds by three cards to
10/13/14 and sets worst-case depth 17. The training's Fox field runs
the fast configuration---the shifted thresholds keep the in-training
opponent inexpensive---while the external evaluation seats the
competitive configuration as the strong benchmark.

\label{sec:env}
The environment covers dealing, skat putting, and the ten tricks.
Suit games use inputs 9--12, grand 24, and null 23. Auction and game
selection remain external, supplied by Fox's bidding front-end or fixed
for controlled evaluations. Environment phases are
$P_{\text{bid}},P_{\text{select}},P_{\text{press}},P_{\text{play}},
P_{\text{over}}$. The first two are placeholders for future policy
support.

States store cards as 32-bit masks in console encoding. Explicit rank
tables resolve tricks. Trump games order jacks as
$\clubsuit\text{J}>\spadesuit\text{J}>\heartsuit\text{J}>\diamondsuit\text{J}$
above trump-suit cards $\text{A}>10>\text{K}>\text{Q}>9>8>7$. Null
games order cards $\text{A}>\text{K}>\text{Q}>\text{J}>10>9>8>7$. A null game ends as soon as the
declarer takes a trick.

We verified these game rules against the server implementation on $120$
mixed seeds.

Terminal reward follows standard Skat game value. Trump games use
\[
g_{\mathrm{trump}}=b\bigl(1+|\text{Spitzen}|
+B_{\mathrm{Schneider}}+B_{\mathrm{Schwarz}}\bigr),
\]
while null games use $g_{\mathrm{null}}\in\{23,35,46,59\}$.
The base value $b$ is 12/11/10/9 for suits and 24 for grand. The
indicators $B_{\mathrm{Schneider}}$ and $B_{\mathrm{Schwarz}}$ record
achieved bonuses; null values depend on the variant. A loss doubles and
negates game value. The announced contract comes from Fox's
game-selection output.

Trump games add a margin term before the zero-sum seat split:
\begin{gather*}
T=\frac{\lambda}{100}(e_w-\tau_w),
\qquad \lambda=0.5,\\
(\tau_{\mathrm{declarer}},\tau_{\mathrm{defenders}})=(61,60).
\end{gather*}
Here $e_w$ is the winning side's eye total and $\tau_w$ its threshold.
The thresholds mirror each other under the $120$-eye sum. The margin
adds a continuous outcome-dependent term to the game value, making
narrow losses less negative. Null games retain pure game value because
their outcomes are binary.
\section{Neural Network}
\label{sec:obs}
All evaluated policies use a flat observation with three components:
a belief context, a history sequence, and three scalar features.
\begin{itemize}
\item \textbf{Belief context (160 planes):} four groups of $32$
  card-specific posteriors represent
  $P(c\text{ at }h\mid\text{own hand})$.
  The four absolute, declarer-centric holders are the declarer, the two
  opponents, and the skat. The observer's own cards have probability
  one at their holder; unseen cards distribute probability over their
  plausible holders, with probabilities summing to one for each card.
  These fixed slots allow belief information to transfer across seats
  without learning seat permutations. Belief-input weights are
  zero-initialized when loading a behavioral-cloning prior, preserving
  its initial policy.
\item \textbf{History sequence ($\mathbf{30 \times 7}$):} each chronological
  play uses five bits for the card index and two for its owner. Trick
  boundaries follow from the sequence position.
\item \textbf{Scalars (3):} normalized declarer eyes, defender eyes,
  and trick number.
\end{itemize}
The encoding is seat-relative, allowing one network to play all three
seats. Unplayed history positions receive owner code $3$, while played
positions use codes $0$--$2$. A valid mask excludes padded positions
from attention and played-card aggregation. Environment and network
share this convention through a runtime flag.

\paragraph{Earlier encodings.}
The belief-free context had 96 planes: hand and skat one-hots, game
type, seat, phase, public blanks, remaining-card counts, and the three
most recent bids. History originally used a $30\times35$ unary
card-owner representation; an optional token encoding added trick
structure.

\label{sec:net}
All architectures share the observation, legal-action masking, card
logits, and value outputs. Training and evaluation can therefore load
them through the same interface.

\subsection{The Convolutional Grid Policy}
\label{sec:conv}
\begin{figure}[t]
\begin{center}
\includegraphics[width=\linewidth]{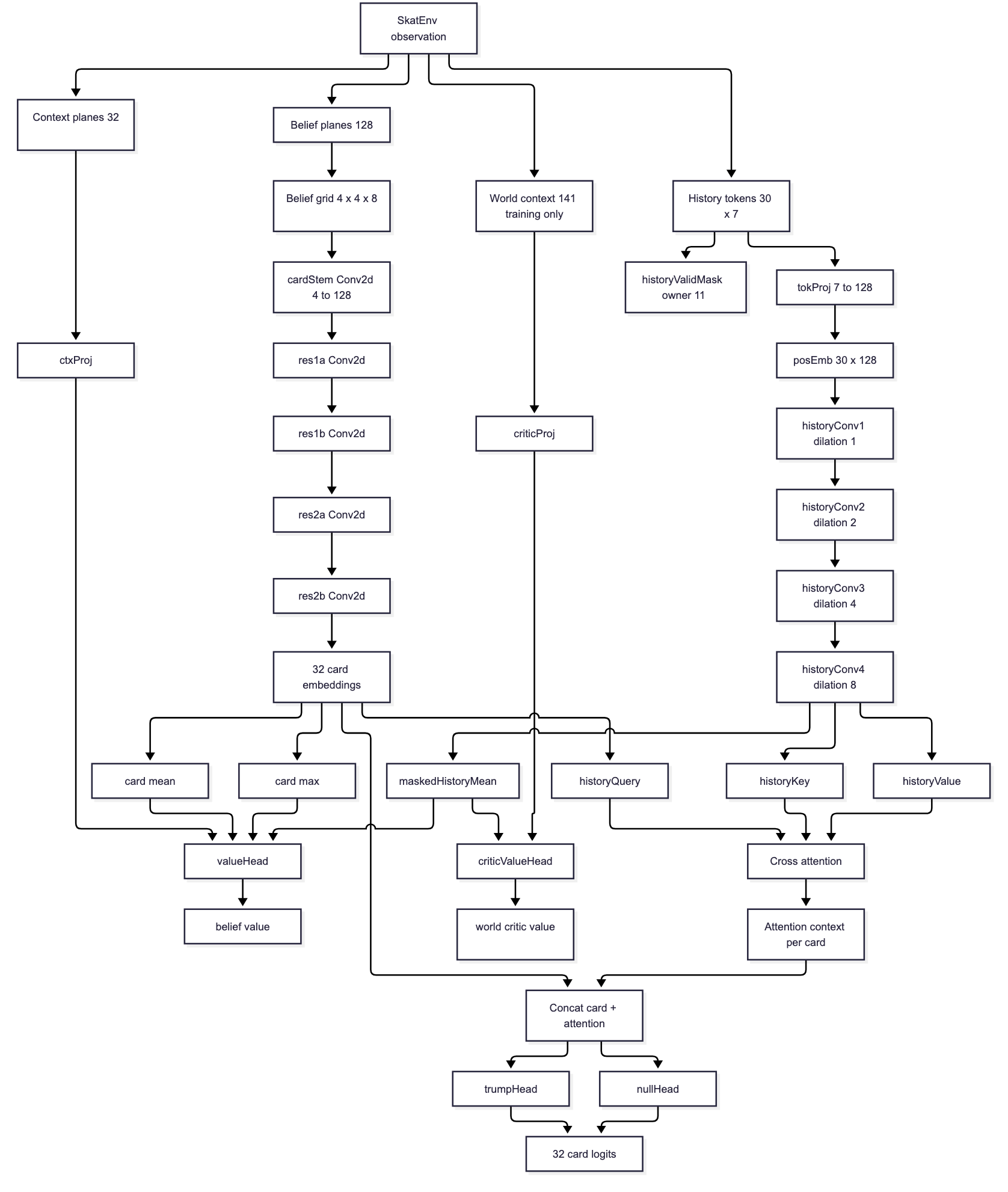}
\end{center}
\caption{The evaluated grid-conv-v2 policy. Belief planes enter the
card tower, masked history passes through four dilated convolutions,
and per-card queries attend over the resulting sequence. The heads
produce card logits, the belief value, and the training-only world
critic.}
\label{fig:conv}
\end{figure}

The evaluated grid-conv-v2 policy combines a card tower with a
convolutional history reader and per-card attention
(Figure~\ref{fig:conv}). Belief planes form a $4\times8$ suit--rank
grid with holder posteriors as channels. A $3\times3$ convolutional
stem and two residual blocks produce per-card features.

Four skip-connected one-dimensional GELU blocks process the history
with dilations $1$, $2$, $4$, and $8$. The valid mask is reapplied
after every block. Each candidate card then queries the masked history
through dot-product attention, allowing different cards to extract
different history features. The output heads produce legal-action
logits, the belief-path value, and a training-only world critic. This
shared interface also supports the earlier architectures below.

\subsection{The Flat Transformer Architecture}
The first generation realizes the shared contract as the compact
transformer encoder:
\begin{itemize}
\item the context is projected by a linear layer to $d=128$;
\item the history tokens are projected by a second linear layer and
  processed by an $L$-layer transformer encoder with 4 heads,
  $d_{\text{ff}}=4d$, and no dropout;
\item the mean-pooled history is concatenated with the context
  projection;
\item three heads: a 32-way trump head (the suit and the grand
  games share it) and a 32-way null card head with the illegal
  actions masked to $-10^4$, and a scalar value head.
\end{itemize}
Separate 32-way heads handle point-trick and null games. This prevents
one card scorer from representing opposing tactical objectives in the
same logits. The game-type feature selects the appropriate head for
each batch row, while the history and belief trunk remains shared. Fox
alone handles null ouvert declaration; the policy only defends these
games.

Two value heads learn the raw-return target. The belief-path value
uses policy-visible trunk features and backpropagates into the trunk.
The training-only world critic additionally receives true-hand
features through an oracle branch. Those features are detached before
entering the critic, preventing hidden-card information from shaping
the policy representation. The luck adjustment enters only through
the advantage $G-b_s$, not through either value target. An earlier
variant based on the always-on world-critic advantage suppressed
policy updates and motivated this separation.

Deeper models retain a shallower checkpoint's layers and scale new
layers by $0.1$. Models with $L=3$ and $L=6$ contain approximately
624k and 1.3M parameters. Batches of up to 64 decisions share the
transformer across parallel environments.

\subsection{The Card-Grid Architecture}
\begin{figure}[t]
\centering
\resizebox{\linewidth}{!}{%
\begin{tikzpicture}[every node/.style={font=\scriptsize},
  box/.style={draw,rounded corners=2pt,minimum height=5mm,inner sep=2.5pt},
  flat/.style={box,fill=blue!15},
  grid/.style={box,fill=green!15},
  lstm/.style={box,fill=red!15},
  conv/.style={box,fill=teal!15},
  shared/.style={box,fill=gray!15},
  head/.style={box,fill=orange!25},
  arr/.style={-{Stealth},thick}]
\node[box,fill=yellow!20] (obs) at (0,0) {observation};
% row 1: the flat
\node[flat] (f1) at (2.8,3.0) {linear $160{\to}128$};
\node[shared] (f2) at (6.2,3.0) {transformer trunk};
\node[head] (f3) at (9.6,3.6) {trump head $256{\to}32$};
\node[head] (f3b) at (9.6,3.0) {null head $256{\to}32$};
\node[head] (f3c) at (9.6,2.4) {value heads};
\draw[arr] (obs) -- (f1); \draw[arr] (f1) -- (f2);
\draw[arr] (f2) -- (f3); \draw[arr] (f2) -- (f3b); \draw[arr] (f2) -- (f3c);
% row 2: the grid
\node[grid] (g1) at (2.8,1.0) {card tower $4{\times}8{\times}4$};
\node[grid] (g2) at (6.2,1.0) {per-card $128$};
\node[shared] (g3) at (9.6,1.6) {transformer trunk};
\node[head] (g4) at (12.8,1.6) {per-card scorers $128{\to}1$};
\draw[arr] (obs) -- (g1); \draw[arr] (g1) -- (g2); \draw[arr] (g2) -- (g3);
\draw[arr] (g3) -- (g4);
% row 3: the relational LSTM
\node[lstm] (l1) at (2.8,-1.0) {LSTM history $30$ tokens};
\node[lstm] (l2) at (6.2,-1.0) {per-card key/value};
\node[lstm] (l3) at (9.6,-1.0) {residual rounds};
\node[head] (l4) at (12.8,-1.0) {dense heads};
\draw[arr] (obs) -- (l1); \draw[arr] (l1) -- (l2); \draw[arr] (l2) -- (l3);
\draw[arr] (l3) -- (l4);
% row 4: the conv (the current)
\node[conv] (c1) at (2.8,-3.0) {masked history (owner 11)};
\node[conv] (c2) at (6.2,-3.0) {4 dilated convs};
\node[conv] (c3) at (9.6,-3.0) {per-card attention};
\node[head] (c4) at (12.8,-3.0) {heads $+$ value};
\draw[arr] (obs) -- (c1); \draw[arr] (c1) -- (c2); \draw[arr] (c2) -- (c3);
\draw[arr] (c3) -- (c4);
\node[anchor=west,font=\footnotesize] at (0.1,3.9) {flat};
\node[anchor=west,font=\footnotesize] at (0.1,1.9) {grid};
\node[anchor=west,font=\footnotesize] at (0.55,-0.1) {relational LSTM};
\node[anchor=west,font=\footnotesize] at (0.1,-2.1) {conv};
\end{tikzpicture}}
\caption{The architecture family: flat transformer (blue), card grid
(green), relational LSTM (red), and the evaluated convolutional grid
policy (teal). Orange nodes are action and value heads; gray nodes
are shared history components.}
\label{fig:grid}
\end{figure}
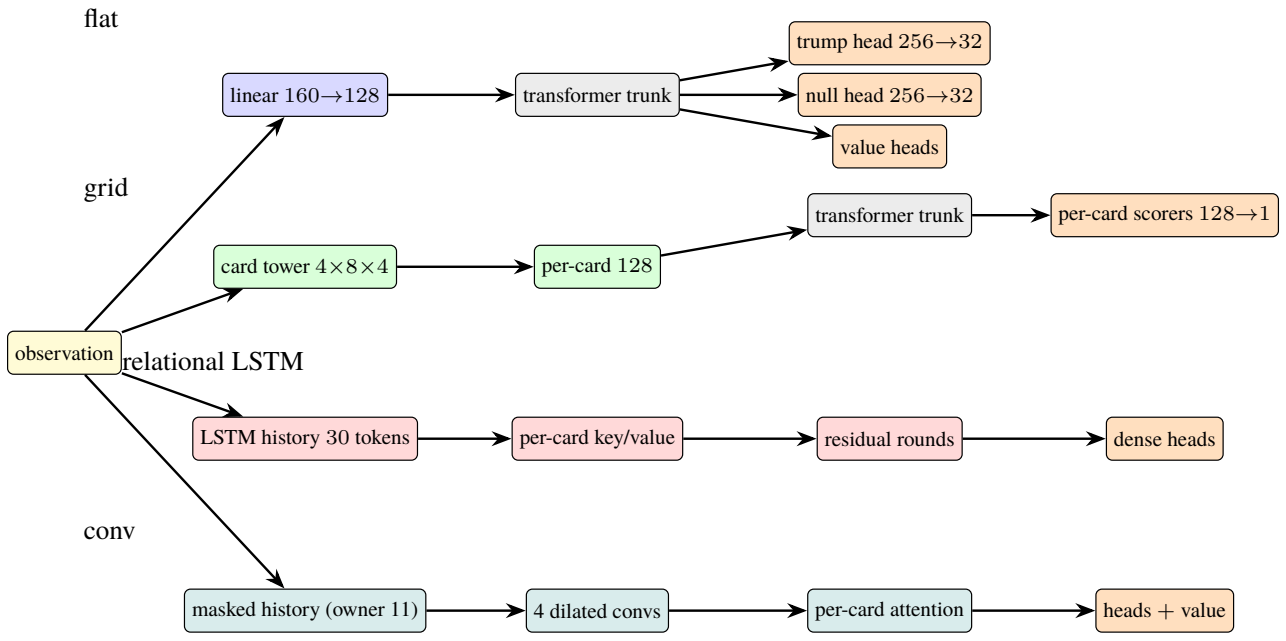

The card-grid variant addresses two limitations of the flat model:
a single linear layer must recover relations among cards, and a dense
32-way head does not explicitly score each card from its own features.
It introduces the card tower later retained by grid-conv-v2
(Figure~\ref{fig:grid}). The four belief groups form a $4\times8$
suit--rank grid with holder posteriors as channels. A $3\times3$
convolutional stem and two residual blocks produce per-card features.
Each feature is concatenated with mean-pooled history and scored
independently by linear trump and null heads. History therefore
conditions every card logit directly. Value heads combine mean- and
max-pooled card features with pooled history and projected context.
The history transformer is identical to the flat architecture's.

At $L=6$, the flat architecture has approximately 1.3M parameters.
The card tower contributes about 0.6M parameters while per-card
scorers replace the dense heads, yielding approximately 1.9M in total.

\subsection{The Relational LSTM Architecture}
The relational variant replaces mean-pooled history with an LSTM and
card-wise residual updates. Four belief groups provide $4\times32$
card planes, with the observer's hand selected by seat. A two-layer
LSTM encodes 34-dimensional history tokens: a 32-card one-hot plus two
owner bits. Its final state $s$ contributes to
\[
x = \mathrm{hand} + \mathrm{played} + W_s s.
\]
History tokens also supply keys and values for cross-attention,
producing a pooled vector $r$. Five residual rounds then update
\[
x \leftarrow x + \mathrm{relu}(M_k x + R_k r + \mathrm{ctx}),
\]
where $M_k$ and $R_k$ are learned $32\times32$ maps. Legal-action
masking is applied to logits derived from the final $x$, while the
value head reads the hand, played cards, LSTM state, and context.
Replacing rather than updating $x$ removed history dependence in an
ablation, so the residual form is retained.

\paragraph{History-dependence diagnostics.}
On held-out positions, history-KL compares the policy distribution
with the distribution obtained after erasing history. The grid prior
scores $0.0000$, compared with $0.4625$ for the relational prior.
Earlier zeroed-history probes similarly reproduced grid-policy outputs
and exposed history-insensitive play. These measurements motivated
the per-card history reader. The same owner-code padding and masks
apply to the relational forward, and its behavioral-cloning prior is
trained directly on this architecture.
\section{Training}
\label{sec:ppo}
\begin{algorithm}[t]
\caption{League scheduling and opponent-field selection}
\label{alg:pfsp}
\begin{algorithmic}[1]\small
\Require self-play, Fox, snapshot-pool and exploiter fields; explicit
  mix $4{:}1{:}2$; policy $\pi_\theta$; record corpus $\mathcal{R}$
\Ensure updated $\pi_\theta$; refreshed pool and resume states
\For{each update $u = 1, 2, \ldots$}
  \For{each environment $e$ in parallel}
    \If{$u \bmod c_1 = 0$}
      \State schedule Fox evaluation with dedicated exam sizing
    \Else
      \State draw a deal through winprob-weighted sampler and an
        opponent field by the mix; include 2:1 Fox-declarer games
    \EndIf
    \If{Fox field}
      \State run auction and assign policy to its resulting seat
    \ElsIf{a frozen snapshot}
      \State let snapshot play its assigned seats and policy
        remaining seats
    \Else
      \State self-play (policy plays all three seats)
    \EndIf
  \EndFor
  \State roll out decisions; collect obs/actions/rewards per
    seat stream
  \If{$u \bmod c_1 = 0$ and $u \geq m_4$}
    \State freeze snapshot, add to pool (cap $m_1$, ELO-style
      eviction of weakest non-protected, seeds and newest protected)
  \EndIf
  \If{$u \bmod c_2 = 0$}
    \State fork an exploiter, train it against frozen main, and
      apply held-out admission gate
  \EndIf
  \If{$u \bmod c_3 = 0$}
    \State resume save (keep $m_2$)
  \EndIf
  \State compute field-conditioned GAE($\lambda$) advantages with
    belief-value bootstrap; clipped PPO update ($m_3$ epochs, MPS)
\EndFor
\end{algorithmic}
\end{algorithm}

Training uses clipped PPO~\cite{schulman2017ppo} over 256 parallel
environments. Actions are sampled from the policy's softmax
distribution at temperature $1$, which applies no additional
sharpening or flattening. Dirichlet exploration noise is disabled.
Per-seat streams use field-conditioned GAE($\lambda$), with
$\gamma=0.99$, $\lambda=0.95$, and a damped belief-value bootstrap.
Running mean and variance estimates (EMA $0.01$) normalize advantages
separately for each field and role. PPO uses $\epsilon=0.1$,
$c_v=0.5$, $c_e=0.02$, four epochs, minibatch KL early stopping, and
equal-amplitude cosine restarts every 1000 updates.

Both value heads learn raw returns with squared error normalized by
detached target variance. Explained variance is therefore
\[
R^2=1-\frac{\operatorname{Var}(G-V)}{\operatorname{Var}(G)}.
\]
A KL penalty anchors the policy to the frozen BC prior with coefficient
$0.0375$ during a warm-up covering 20\% of training, then decays to
zero. Algorithm~\ref{alg:ppo} specifies one update. We set the league
constants to $c_1=20$, $c_2=75$, $c_3=50$ and $m_1=256$, $m_2=3$,
$m_3=4$, $m_4=100$ (the snapshot warm-up), and the mix to $4{:}1{:}2$
(the pool $4/7$, self-play $1/7$, Fox $2/7$).

\paragraph{Earlier configurations.}
Per-batch target standardization previously mixed standardized targets
with raw returns. Removing it restored consistent units throughout
rollout values, GAE, and optimization. Earlier runs also retained a
permanent BC-anchor floor. Immediate removal degraded training, so
current schedules wait until after warm-up. the experiments section
evaluates these changes.

\begin{algorithm}[t]
\caption{One record-mode PPO update}
\label{alg:ppo}
\begin{algorithmic}[1]\small
\Require frozen BC prior $\pi_0$, record corpus
  $\mathcal{R}$
\Ensure updated $\pi_\theta$; refreshed pool and resume states
\State schedule opponent fields and records as in
  Algorithm~\ref{alg:pfsp}
\For{each environment $i$ in parallel}
  \State setDeal: hands, skat, game, press,
    bids, and deal win probability $w_i$ from $r$
  \While{game is not over}
    \If{policy's seat is to move}
      \State store $(o, a, \log\pi_\theta(a), \mathrm{seat}, i)$
        from masked sample
    \Else
      \State Fox or frozen snapshot plays (no batch entry)
    \EndIf
  \EndWhile
  \State assign each seat's terminal payoff to its last entry
\EndFor
\For{each per-seat stream $s$}
  \State $A \leftarrow$ GAE($\lambda$) with belief-value
    bootstrap ($\gamma=0.99$, $\lambda=0.95$; value's influence
    bounded by weak-value damping)
  \State z-score advantages per field and role with EMA-smoothed
    running statistics
\EndFor
\For{epoch $\leftarrow 1$ to $E$}
  \For{each mini-batch}
    \State $r_t(\theta) = \exp(\log\pi_\theta(a) - \log\pi_{\theta_{\mathrm{old}}}(a))$
    \State $L^{\mathrm{CLIP}} = \min(r_t A,\ \operatorname{clip}(r_t, 1{-}\epsilon, 1{+}\epsilon) A)$
    \State $L \leftarrow -\frac{1}{|B|}\sum_b L^{\mathrm{CLIP}}_b + c_v (V_\theta(s) - G)^2 - c_e H(\pi_\theta)
      + c(u)\, \max\big(0, \frac{1}{|B|}\sum (\log\pi_\theta(a) - \log\pi_0(a))\big)$
    \State update parameters with Adam
  \EndFor
\EndFor

\end{algorithmic}
\end{algorithm}

Current runs use the terminal \emph{eyes ladder} in
Algorithm~\ref{alg:reward}. Six eye buckets assign declarer levels
from $-3$ to $+3$, with a $/100$ within-bucket ramp. Defenders
receive the mirrored reward; null games use $\pm1$. This
normalizes game types without a separate margin channel.

\paragraph{Earlier reward modes.}
Optional modes retain Seeger scoring, symmetric stakes, binary wins,
and the deal-expectation baseline $b_s$. Seeger scoring uses achieved
game value $v$, computed from the base value, multipliers, hand and
ouvert bonuses, and Schneider/Schwarz bonuses; null values are fixed
at 23/35/46/59. The signed eye-margin channel belongs to the earlier
Seeger mode, not the current ladder. Per-trick eye shaping was removed
because it credited only the third player, did not telescope, and
encouraged greedy trick-taking.

\begin{algorithm}[t]
\caption{Terminal rewards under eyes ladder}
\label{alg:reward}
\begin{algorithmic}[1]\small
\Require terminal env state, declarer's eyes $e$, game type $g$
\Ensure per-seat rewards $r$
\State $\text{win} \leftarrow$ ($g$ null $\wedge$ declarer took no trick) $\vee$
  ($g$ suit/grand $\wedge\; e \ge 61$)
\If{$g$ null}
  \State $r_{\text{decl}} \leftarrow (win\;?\; +1 : -1)$; each defender
    $r \leftarrow -r_{\text{decl}}$
\Else
  \State map $e$ to level $a$: Eigenschwarz $0 \mapsto -3$,
    Eigenschneider $1$--$30 \mapsto -2$, loss $31$--$60 \mapsto -1$,
    win $61$--$89 \mapsto +1$, Schneider $90$--$119 \mapsto +2$,
    Schwarz $120 \mapsto +3$
  \State add a $/100$ within-bucket ramp to $a$, capped at amplitude
    $0.29$ so wins and bonuses dominate gaps
  \State $r_{\text{decl}} \leftarrow a$; each defender $r \leftarrow -a$
\EndIf

\end{algorithmic}
\end{algorithm}
\paragraph{Earlier deal-expectation baseline.}
Before field-conditioned GAE, training reduced deal-luck variance by
subtracting an expected payoff from the return. The corpus stores a
per-deal win probability $w$ in the range 0--10000; typical means are
$0.67$ for suit, $0.90$ for grand, and $0.30$ for null. For deal-time
bid value $v_b$, the $v_b+50$ variant uses
\[
  b=(v_b+50)w-(2v_b+40)(1-w),
\]
with $b/2$ for each defender and the reward channel's $/100$ scale.
The default $2v_b+50$ variant replaces the first coefficient
accordingly. This yields
\[
A=
\begin{cases}
(1-w)(3v+90), & \text{declarer wins},\\
-w(3v+90), & \text{declarer loses}.
\end{cases}
\]
The adjustment changes only the estimator, never the observation or
policy input. It therefore preserves the optimal policy while making
advantage relative to expected deal strength.

\subsection{Advantage Baselines in the Partial-Information Game}
\label{sec:baselines}
Current runs use field-conditioned GAE with the belief-value
bootstrap, damping the value estimate's influence and normalizing
separately for each (field, role) pair. This addresses a failure
observed with earlier learned baselines while retaining the previous
$b_s$ estimator as modes 1--2.

\paragraph{Earlier critics and their failure mode.}
We compared $V_{\mathrm{bel}}(s)$, based on policy-visible posterior
features, with $V_\Omega(s)$, conditioned on the full deal. For the
Monte Carlo variants used in these ablations,
\[
A=G-V(s),\qquad \mathbb{E}[A\mid s]=V^\pi(s)-V(s).
\]
A critic trained on the current policy's return can therefore follow
a deteriorating policy downward, reducing the advantage signal that
should correct the decline.

The always-on $V_\Omega$ baseline showed this effect at full scale.
Fox return fell to $-42$ while KL and entropy stayed moderate. A
300-update comparison initially favored $V_\Omega$, but degradation
emerged over approximately 1000 updates. Plotting mean return beside
mean baseline per update provides the diagnostic: a baseline tracking
the falling return indicates the same failure. An intermediate
schedule used $V_\Omega$ every tenth update and $b_s$ otherwise. It
improved defender performance but introduced a two-stream
normalization artifact, motivating the bounded bootstrap used now.

\subsection{The Seeger Exam Metric and the Score-Sheet Attribution}
\label{sec:seeger}
Internal evaluation provides training diagnostics and snapshot
admission, not the final strength comparison. The original \emph{Fox
return} is an EMA-smoothed signed game value over Fox-field games. It
underweights declarer stakes because a uniform seat draw assigns one
third of games to declaration and weights each result by game value
alone. Decoding also matters: sampled policies achieved approximately
20--25\% defender wins, versus approximately 5--10\% under argmax
decoding against the same opposition.

The adopted \emph{Seeger exam} instead uses the score-sheet formula
\[
\mathrm{Seeger}=\Sigma\mathrm{pts}+50\cdot(W-L)+
40\cdot\mathrm{OppLosses}.
\]
For achieved game value $v$, each game's seat contributions are
\begin{align*}
S_D&=\begin{cases}
2v+130,&\text{declarer wins},\\
-2v-50,&\text{declarer loses},
\end{cases}\\
S_F&=\begin{cases}
-v+90,&\text{declarer wins},\\
v-10,&\text{declarer loses}.
\end{cases}
\end{align*}
for declarer and each defender. Their window mean is EMA-smoothed as
the Seeger-Fabian score metric. Snapshot admission compares this value with a slow
EMA of previous exams, avoiding both a strict record threshold and a
flat noise margin. Raw scores vary by approximately
$100$--$200$ points; under the older win-rate mixture, approximately
24 games per exam produced window noise of about 20 points. Dedicated
exam sizing addresses this limitation.

Score-sheet validation also restored hand and ouvert flags in record
fields 16 and 35. Per-player columns now follow seats from game to
game, rather than assigning every declarer result to the policy.

\paragraph{Internal and external comparisons.}
Internal exams use the sampled policy against the training Fox on the
mixed field. External evaluation uses argmax decoding against the
full-strength Fox on fixed deals. Their rankings can therefore differ:
t-run update 5600 improved the internal exam but scored below update
4200 externally. PPO optimizes league advantages, while
the Seeger-Fabian score metric guides snapshot admission. Strength claims use the
external benchmark.

\subsection{Belief Updates from the Fox Rules}
The belief planes use 118 deterministic constraints from the
confidence-100 tier of Fox's declarative engine. Each rule excludes a
card set from a target holder when its logical condition holds. The
implementation zeros that holder's probability mass and renormalizes
the remaining holders, preserving unit probability for every card.
Rules trigger on deals, the second card of a trick, and trick
completion. They represent bidding and skat exclusions, failure to
follow suit, following high or low, trump analogues, jack-gap chains,
and score-dependent defense thresholds. Probabilistic rules outside
the confidence-100 tier and human-document annotations remain future
work. Experiments compare partial and complete rule sets to isolate
the effect of sharper posteriors.

\subsection{Symmetry-Augmented Learning}
\label{sec:aug}
Current training uses canonicalization to exploit suit symmetry.
Write card play as $(n{=}3,C,S,A,O,T,R)$, with card universe $C$,
state $s=(h_0,h_1,h_2,k,\tau)$, observations
$o_i(s)=(h_i,\tau)$, legal actions $A$, transition function $T$, and
reward $R$.

For $\sigma\in S_4$, a valid card map is
\[
(u,r)\mapsto(\sigma(u),r),
\]
applied only to the 28 non-jack cards. The four jacks remain fixed,
preserving their absolute trump order. Legality, trick winners, and
outcomes therefore transform consistently. Grand and null games are
invariant under all $4!=24$ relabelings. Suit games also change their
base value, with clubs, spades, hearts, and diamonds worth 12, 11, 10,
and 9. The environment selects the canonical orbit representative by
mapping trumps to clubs and sorting the other suits by their non-jack
card bit-vectors.

Under update-time augmentation, suit-game advantages require the
correction
\[
\Delta A=\frac{\partial A}{\partial v}(v_\sigma-v),
\]
because reward and $b_s$ are affine in game value. Deal win probability
is invariant, while the trump plane follows the relabeling.

\paragraph{Earlier update-time augmentation.}
Augmentation sampled one of 24 relabelings for each minibatch entry and
appended the transformed observation, mask, and action after the true
entry. Belief card indices and suit-typed context planes permuted with
the suit map. History card codes changed while owner bits remained;
game type, seat, phase, bids, and scalars copied unchanged.

True entries retained clipped PPO with rollout-time
log-probabilities. Relabeled entries used the same advantage in a pure
policy-gradient term to encourage
$\pi(a'\mid o')=\pi(a\mid o)$, since their old importance ratio was
unknown. Their log-probability was floored at $-6$ after earlier
Oracle-baseline batches produced policy-loss spikes and unstable KL.
Entropy and critic losses use true entries only.

Augmentation approximately doubles policy forward and backward work
and increased end-to-end wall time by about 15--20\%. It aims to share
learning across suit relabelings, but also moves away from a
non-equivariant behavioral-cloning anchor. A 300-update,
16-environment A/B did not separate augmented and unaugmented curves
beyond the approximately 20-point exam-window noise, leaving
long-horizon benefits untested.

\paragraph{Implementation history.}
The first implementation moved jacks along with their suits. This
changed trick winners and invalidated inherited outcome and eye credit.
Keeping jacks fixed restored the transformation above; the affine
correction handles the remaining change in game value. A separate
evaluation defect arose when zero history padding was interpreted as a
real card play. Owner-code padding and masked attention now compose
with canonicalization without changing owner semantics.
\subsection{The Seeger Reward, the Eyes Channel, and the Information Bell}
\label{sec:reward}

\paragraph{Current field-conditioned GAE reward.}
The current mode z-scores each advantage against the running statistics
of its own (field, role) pair. Fox games, snapshot-pool games, and
self-play therefore normalize against separate histories: performance
against a weak seed is measured relative to that seed, and performance
against the Fox relative to the Fox. The opponent-blind $b_s$ and
belief-value baselines are replaced by a GAE($\lambda$) bootstrap with
$\gamma=0.99$ and $\lambda=0.95$. Temporal credit decays smoothly
relative to a flat Monte-Carlo return, and the $\lambda$ discount
bounds the influence of a weak value estimate. The information bell
and eyes channel are retired in this mode; the belief value at the deal
root instead absorbs deal strength.

\paragraph{The Seeger term.}
The reward uses the per-game \emph{Seeger term} recorded on tournament
score sheets, with arithmetic validated against the reference sheet.
The declarer receives $+v+50$ on a win and $-2v-50$ on a loss, where
the $(W-L)\cdot 50$ row is the declarer-only term. Each defender
receives $+40$ on the declarer's loss and $0$ on the declarer's win.
The winning row sums to $v+50$ and the losing row to $-2v+30$, so this
form is positive-sum by design. Running normalization absorbs the
overall level before the reward reaches the gradient.

\paragraph{Earlier two-channel and information-bell design.}
The preceding reward search first tested \emph{pure eyes}, with the
declarer maximizing $\mathrm{eyes}/120$ and the opponents minimizing
it. Declarer strength collapsed within a few hundred updates: eyes do
not distinguish the $60$-point loss from the $61$-point win, unbaselined
deal luck dominated the signal, and maximizing eyes does not maximize
wins because the Schneider and Schwarz bonuses and risk structure
differ. A binary \emph{pure win} signal ($1/0$) restored the threshold
but could not distinguish play quality among wins of equal value. The
resulting earlier design combined the Seeger threshold with a second
channel based on the \emph{signed eye margin}.

In that design, the Seeger and margin components were z-scored
independently using per-role slow EMA statistics, then summed with the
eyes at half weight. Independent normalization prevented the margin
coefficient $\lambda$ from being erased by the scale of the raw Seeger
term and allowed equal-Seeger games to be differentiated by eyes. A
separate \emph{information bell} applied a Gaussian weight in
$|\mathrm{wp}-0.5|$ to the mixed advantage, giving the greatest weight
to near-50\% deals while retaining nonzero weight near the extremes.
The $b_s$ deal-expectation subtraction centered the advantage on the
deviation from the expected outcome, whereas the bell scaled its
contribution. Linear surprise $(\mathrm{won}-\mathrm{wp})$ remained
the deal-luck-adjusted quality measure for pool votes; the bell affected
only advantages.

The full-deal $\mathrm{wp}$ is not observable to opponents at decision
time. These earlier corrections were therefore AIVAT-style ex-post
adjustments computed offline with cards revealed: deal-level constants
shifted or scaled the whole game's signal uniformly, without changing
per-move differentials or supplying hidden information to individual
decisions. The current GAE mode above replaces this normalization and
baseline scheme.

\subsection{The League Evolution and the Exploiter Phases}
\label{sec:league}
Current pool members are sampled uniformly, so each of $n$ snapshots
has probability $1/n$. The weakest unprotected member is evicted
first, while seeds and the two newest members remain protected. New
snapshots receive a conservative admission prior of $0.35$. An
earlier league revision held 20 seats; the curriculum configuration
below uses the larger cap of 256.

Exploiters train in phases rather than single minibatches. Each of
three staggered slots forks the current policy and trains for 60
mini-rollouts against a frozen main. An AlphaZero-style admission
gate compares candidates with that frozen
main~\cite{silver2017alphazero}. Each phase trains only on candidate
entries, since using the main's entries produces invalid off-policy
importance ratios. The novelty term's JS-capped divergence from the
main is computed on the same device as the candidate update, and
per-seat rewards provide the correct defender credit.

Minibatch KL early stopping at $0.03$ limits total movement beyond
the per-entry PPO clip. Equal-amplitude cosine restarts every 1000
updates are intended to escape learning plateaus.

\subsection{The Curriculum: PFSP with the Fox}
\label{sec:pfsp}

\begin{figure}[t]
\begin{center}
\includegraphics[width=\linewidth]{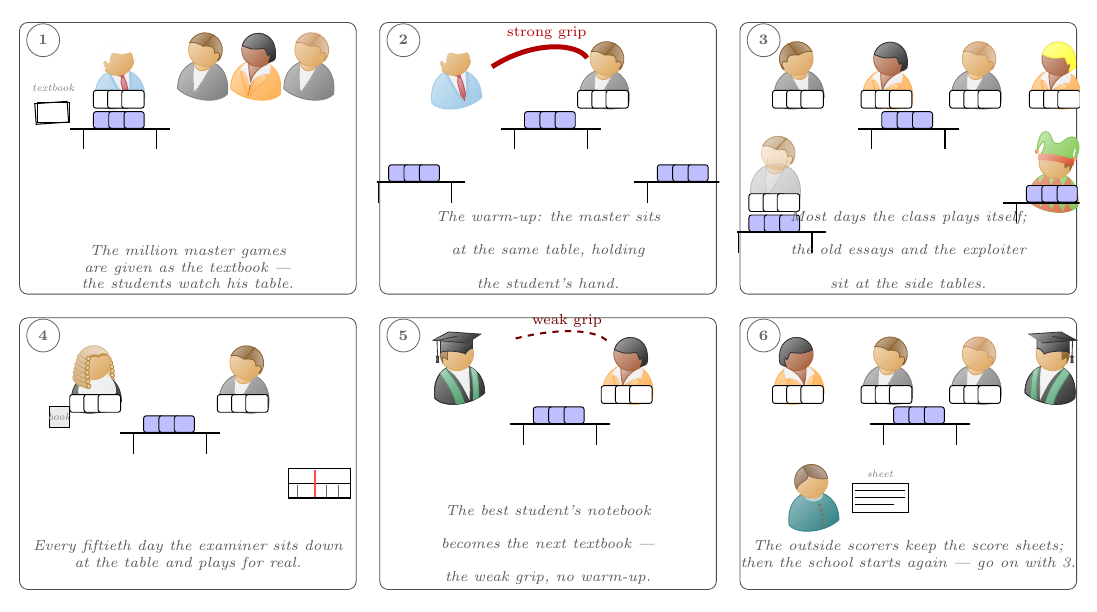}
\end{center}
\caption{Training cycle. Panels 1 and 2 show BC initialization and
warm-up anchoring. Panel 3 shows routine training against the current
policy, frozen snapshots, and exploiters. Panel 4 shows periodic Fox
evaluation, panel 5 continuation with a reduced anchor weight, and
panel 6 external scoring before the next cycle.}
\label{fig:classroom}
\end{figure}

Figure~\ref{fig:classroom} summarizes training and evaluation.
Opponent selection has three principal fields:
\begin{enumerate}
\item \textbf{Self-play:} the current policy plays all three seats.
\item \textbf{Fox:} Fox handles auction, game selection, and skat
  putting, then plays through the client-pool interface. The learned
  policy occupies the seat left by the auction. Declarer rotation
  exposes it to all three roles.
\item \textbf{Frozen pool:} snapshots are taken every 20 updates and
  play against the current policy. The curriculum configuration caps
  the pool at 256 and applies the protection and eviction rules above.
  Admitted exploiters occupy ordinary snapshot slots
  ($\text{FIELD}_{\text{exploit}}$).
\end{enumerate}
The current \emph{$4{:}1{:}2$ mixture} assigns $4/7$ of games to the
frozen pool, $1/7$ to current self-play, and $2/7$ to Fox. Self-play
can also be disabled. Fox is sampled as a separate category, not as a
past-policy snapshot. On every twentieth update, approximately 80\%
of environments use Fox for evaluation, keeping exams distinct from
the ordinary mixture. Earlier Fox-heavy configurations produced noisy
updates with little useful gradient.

Frozen snapshots also provide a direct progress measure. Current
self-play has an approximately 50\% outcome rate by symmetry, whereas
improvement against earlier policies is observable as policy strength
changes.

\paragraph{Earlier win-rate weighting.}
The retained IRumAI configuration maintains per-member win-rate EMAs
($\alpha=0.2$), sets sampling weights to
$\max(1-\mathrm{wr},0.05)$, and renormalizes every 50 updates.
Difficult opponents therefore receive more games until the learner
improves against them. However, current self-play remains near
$\mathrm{wr}=0.5$ and can dominate the normalized mixture as fixed
opponents become easier. Uniform pool sampling avoids that
concentration.

\paragraph{Exploiter admission and continuation.}
Exploiter phases follow the league section, using dedicated
agents trained against the main policy as in AlphaStar. Because one
candidate seat plays against two incumbent seats, equal-strength
parity is
$\frac{1}{3}p_d+\frac{2}{3}(1-p_d)$, not 50\%. With measured
$p_d\approx0.83$, parity is approximately 39\%, and the admission
threshold is three points above this value. A corrected
per-seat credit assignment is essential for defenders.

Continuation runs initialize both the next policy and its first
frozen opponent from the previous generation. New runs therefore
train against their predecessors from the first update.

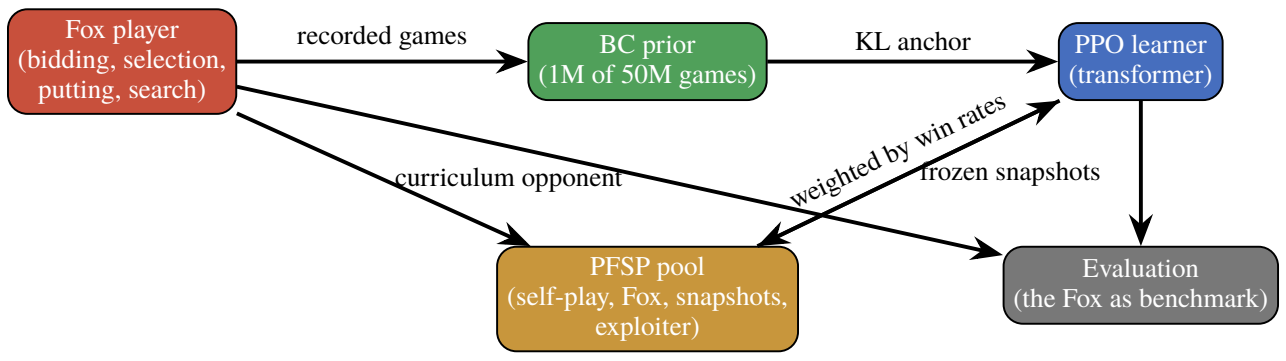
\begin{figure}[t]
\begin{center}
\definecolor{Foxcol}{RGB}{200,80,60}
\definecolor{bccol}{RGB}{80,160,90}
\definecolor{ppocol}{RGB}{70,110,190}
\definecolor{poolcol}{RGB}{200,150,60}
\definecolor{evalcol}{RGB}{120,120,120}
\resizebox{\linewidth}{!}{%
\begin{tikzpicture}[scale=0.62, every node/.style={transform shape},
  box/.style={draw, rounded corners, align=center, minimum height=9mm,
              text=white, font=\small},
  arr/.style={-{Stealth}, thick}]
\node[box, fill=Foxcol] (Fox) at (0,0) {Fox player\\ (bidding, selection,\\ putting, search)};
\node[box, fill=bccol, right=3.4cm of Fox] (bc) {BC prior\\ (1M of 50M games)};
\node[box, fill=ppocol, right=3.4cm of bc] (ppo) {PPO learner\\ (transformer)};
\node[box, fill=poolcol, below=1.7cm of bc] (pool) {PFSP pool\\ (self-play, Fox, snapshots,\\ exploiter)};
\draw[arr] (Fox) -- node[above, font=\small] {recorded games} (bc);
\draw[arr] (bc) -- node[above, font=\small] {KL anchor} (ppo);
\draw[arr] (Fox) -- node[right, font=\small] {curriculum opponent} (pool);
\draw[arr] (ppo) -- node[right, font=\small] {frozen snapshots} (pool);
\draw[arr] (pool) -- node[above, sloped, font=\small] {weighted by win rates} (ppo);
\node[box, fill=evalcol, below=1.7cm of ppo] (eval) {Evaluation\\ (the Fox as benchmark)};
\draw[arr] (ppo) -- (eval);
\draw[arr] (Fox) -- (eval);
\end{tikzpicture}}

\end{center}
\caption{Earlier FOX-PPO organization. Fox supplies the BC prior, a
curriculum opponent, and the evaluation benchmark. The learner
contributes frozen snapshots; opponent weights reflect the earlier
win-rate-weighted PFSP configuration.}
\label{fig:arch}
\end{figure}

Figure~\ref{fig:arch} retains the earlier generational organization
for comparison with the current mixture above. During rollout, Fox
uses its auction to determine declarer and bids, rotates declarer to
the top, and supplies game selection and skat putting. A static
32-entry table maps between console and Fox card encodings. Fox turns
use sequential client-pool calls; policy turns use batched network
inference across environments. In the earlier weighting scheme,
outcomes update per-member win rates every 50 updates.

\subsection{The 2:1 Player Mix}
Earlier runs used only 1:2 seating, with one policy seat and two
external opponents. This never placed two policy defenders against an
external declarer. Current non-exam opponent games are divided evenly
between 1:2 and 2:1 seating. In the latter, two policy seats share
the table with one Fox or pool opponent.

Cached auction outcomes determine the declarer, so roles are not
forced. Each policy seat produces a separate stream with its own
reward and advantage. The 2:1 games double policy data per game,
giving roughly $1.5\times$ as many entries per opponent game at the
balanced split. Both seats update shared parameters, allowing
coordination between policy defenders to be learned. Exam windows
retain 1:2 seating for comparable Seeger scores across runs.

\subsection{The Behavioral-Cloning Prior}
\label{sec:prior}
\begin{algorithm}[t]
\caption{Warm start from BC prior}
\label{alg:anchor}
\begin{algorithmic}[1]\small
\Require prior checkpoint, target depth $L$
\Ensure warm-started policy $m$, frozen reference $\pi_0$
\State build shell $m$ with depth $L$ and context width $96$
\State \textsc{load} prior's \emph{model.pt} into $m$
\If{context-projection width $= 96$ and encoder depth $= L$}
  \State keep direct load
\Else
  \State rebuild a fresh shell and copy per-tensor from a
    same-shape temp; widened context-projection columns stay zero-init, so
    policy behaves exactly like prior
\EndIf
\If{$L$ exceeds prior's depth}
  \State scale appended layers' weights by $0.1$: deeper
    network starts at prior's behavior
\EndIf
\State move $m$ to device; clone frozen reference
  $\pi_0 \leftarrow m$ for anchor-KL
\end{algorithmic}
\end{algorithm}
Algorithm~\ref{alg:anchor} initializes PPO from a behavioral-cloning
prior. The source data are deals and play records from 50 million
engine-played games in the server's csv format. The extractor replays
each recorded deal, skat put, and play sequence through the
environment, rotates declarer to the top, and stores every
(observation, expert-card) pair. Twenty chunks yield approximately
27 million pairs.

The prior uses streaming cross-entropy over the card head, batches of
4096, Adam, gradient clipping, and five epochs on MPS. Loss decreases
from $2.49$ to below $2.0$ over the first epochs. Its checkpoint
initializes PPO and optionally provides an early KL anchor to the
expert action distribution, following IRumAI.

The current prior uses grid-conv-v2 from the architecture section,
with the same masked history and card-attention interface as PPO.
External evaluation compares the pure clone with trained policies,
showing strong declarer play but weaker coordinated defense. The
t-run therefore starts from this clone with history masking and
canonicalization enabled.
\section{Experiments}
\label{sec:experiments}
We compare three current configurations. The s-run uses the relational
architecture with canonicalization and pre-mask history semantics. The
t-run uses grid-conv-v2 initialized from the original BC prior, with
history masking and canonicalization enabled. The u-run retains this
architecture but uses the retrained prior and full league
configuration: a $4{:}1{:}2$ field mixture, snapshots every 20
updates, a 256-member cap, pre-validation admission, and resume saves.
These successive configurations differ in several respects, so the
comparison is not a controlled architectural ablation.

All three use the mixed corpus of 927,937 suit, grand, and null deals,
256 environments, and minibatches of 4096. Pool metrics measure the
sampled policy against the training Fox ($n{=}1$ search settings);
external evaluation uses argmax decoding against full-strength Fox on
fixed deals. Every twentieth update assigns approximately 80\% of
environments to Fox exams, yielding about 102 games rather than the
approximately 24 games produced by the earlier win-rate mixture.

The C++ implementation uses libtorch 2.9.1 on Apple MPS. Updates take
approximately 7--8 seconds at 256 environments on an Apple M4 Pro,
placing a 10,000-update run near 12 hours on an otherwise free device.
The first process may additionally spend several minutes compiling
Metal shaders; subsequent runs reuse the cache.

\begin{figure}[t]
\begin{center}
\includegraphics[width=\linewidth]{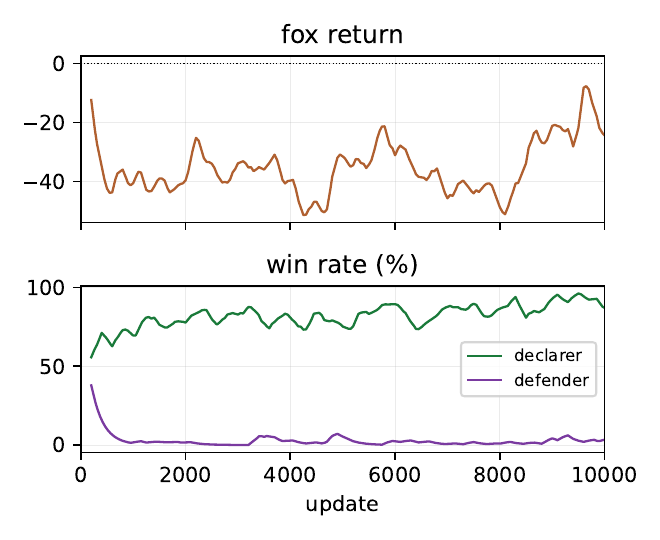}
\end{center}
\caption{An early 64-environment run over 10,000 updates. Curves show
running averages of 20 over the EMA-smoothed signed Fox return and
per-role win rates against the training Fox.}
\label{fig:traj}
\end{figure}

\paragraph{Earlier 64-environment baseline.}
Figure~\ref{fig:traj} retains the first complete 10,000-update flat
architecture run. Its early decline led to a long plateau and later
recovery, while defender wins remained in single digits.
Table~\ref{tab:evals} reports its fixed-deal checkpoints and two
belief-rule arms. Declarer wins increased from the prior's 82.9\% to
90.3\% at the final checkpoint, but defender wins remained between
1.4\% and 2.5\%. Net eyes improved only from $-15.8$ at update 3000
to $-14.8$ at the end. These earlier results motivate stronger
history processing but are not directly comparable with the mixed
league runs below.

\begin{table}[t]
\begin{center}
\resizebox{\linewidth}{!}{%
\begin{tabular}{lcccccc}
\toprule
checkpoint & prior & $u{=}3000$ & $u{=}6000$ & final & partial belief & full belief \\
\midrule
declarer rate (\%) & 82.9 & 83.7 & 87.0 & 90.3 & 88.5 & 90.3 \\
declarer mean points & n/a & $+108.1$ & $+117.1$ & $+124.5$ & $+118.1$ & $+124.0$ \\
defender rate (\%) & 2.2 & 2.5 & 1.4 & 2.4 & 1.2 & 1.2 \\
defender mean points & n/a & $-76.2$ & $-78.2$ & $-77.3$ & $-78.7$ & $-78.5$ \\
net eyes per game & n/a & $-15.8$ & $-16.0$ & $-14.8$ & $-16.9$ & $-16.4$ \\
\bottomrule
\end{tabular}}
\end{center}
\caption{Earlier fixed-deal results against full-strength Fox.
Columns show the flat-run prior and checkpoints, followed by partial
and complete 118-rule belief arms. Outcomes are declarer and defender
win rates and mean game points; net eyes use random seating with
roughly one third declarer games. Each checkpoint has 123 declarer and
277 defender games.}
\label{tab:evals}
\end{table}

\begin{table}[t]
\begin{center}
\resizebox{\linewidth}{!}{%
\begin{tabular}{lcccccc}
\toprule
run & $u{=}100$ & $u{=}500$ & $u{=}1000$ & $u{=}3000$ & $u{=}5000$ \\
\midrule
s: Fox\_see & 35.1 & 45.1 & 56.7 & 50.6 & 41.9 \\
s: dcl / def & 52.2/40.8 & 46.7/30.6 & 47.1/35.5 & 46.3/33.1 & 60.1/34.9 \\
t: Fox\_see & 36.5 & 46.3 & 49.1 & 55.6 & 67.3 \\
t: dcl / def & 55.9/36.9 & 58.5/33.8 & 56.0/34.4 & 55.8/35.4 & 61.8/32.8 \\
u: Fox\_see & 22.3 & 45.5 & 62.1 & 58.6 & \textbf{73.8} \\
u: dcl / def & 43.9/34.3 & 57.7/36.6 & 58.3/42.1 & 55.9/32.7 & 61.4/40.4 \\
v: Fox\_see & \textbf{48.9} & 47.6 & 62.1 & 60.4 & 47.7 \\
v: dcl / def & 70.1/41.9 & 67.5/45.4 & 65.4/39.4 & 61.7/43.0 & 64.9/39.9 \\
w: Fox\_see & 46.3 & \textbf{66.3} & \textbf{64.9} & \textbf{72.3} & 51.9 \\
w: dcl / def & 56.8/39.9 & 61.6/47.9 & 58.6/40.1 & 69.0/37.7 & 67.3/35.7 \\
\bottomrule
\end{tabular}}
\end{center}
\caption{Fox-field exam metrics at selected updates. The Seeger-Fabian
score metric
is the EMA-smoothed Seeger score against training Fox; dcl/def gives
declarer and defender win rates.}
\label{tab:runs}
\end{table}

\begin{figure}[t]
\begin{center}
\includegraphics[width=\linewidth]{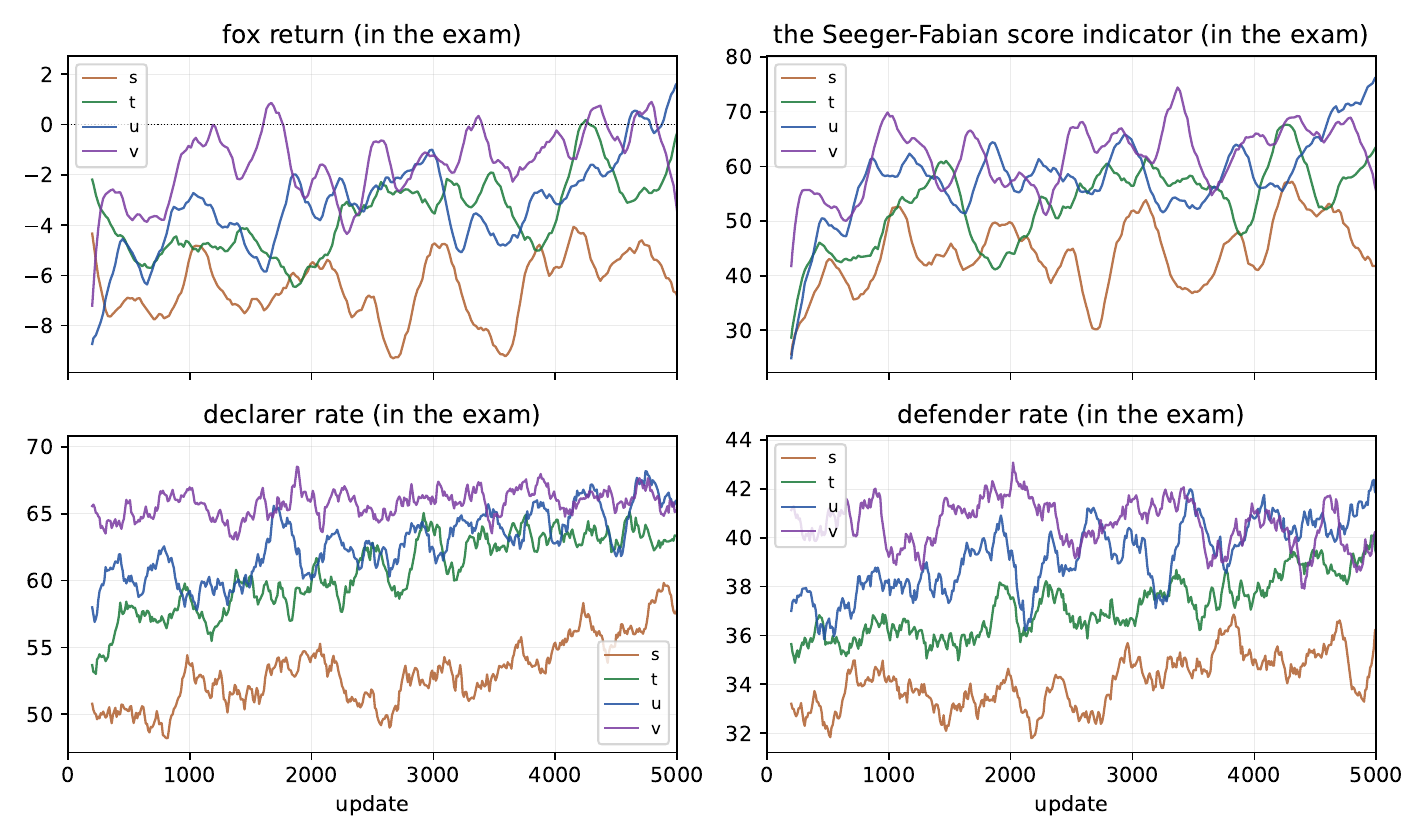}
\end{center}
\caption{Fox return, the Seeger-Fabian score metric, and per-role exam
rates for
runs s, t, u, and v. Curves show running averages of 20. Fox return is
the EMA-smoothed signed-point average against training Fox.}
\label{fig:runs}
\end{figure}

\begin{figure}[t]
\begin{center}
\includegraphics[width=\linewidth]{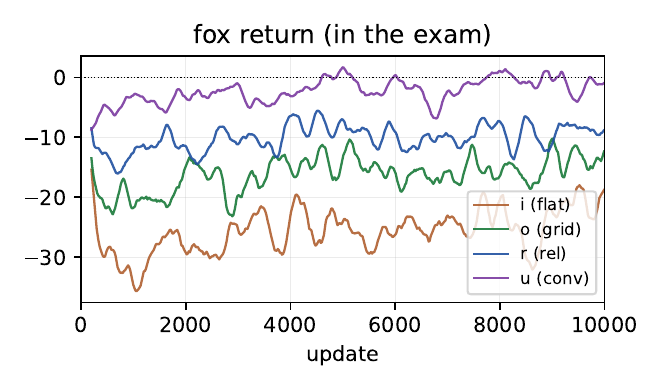}
\end{center}
\caption{Fox return for representative flat (i), grid (o), relational
(r), and convolutional (u) runs, with running averages of 20. Training
recipes differ across generations, so this is a historical rather than
controlled comparison.}
\label{fig:crossnet}
\end{figure}

Figure~\ref{fig:runs} and Table~\ref{tab:runs} separate the four
current trajectories. The relational s-run improves early but then
fluctuates without sustained progress, and its defender performance
remains below its declarer performance. The convolutional t-run
continues improving through update 5000 and becomes the first
configuration in this series to sustain positive signed-point average
against training Fox. The u-run follows t initially but improves
faster after its retrained prior and full league configuration are
introduced: at update 5000, the Seeger-Fabian score metric reaches 73.8 compared
with 67.3 for t. Finalized over 10{,}000 updates, the u-run peaks at
88.2 around update 5100 and its best Fox return reaches
3.40; late-run exploration loss then degrades the score metric to
67.9 at the end. The v-run anchors on the u-run's best-Fox checkpoint,
starts far above the earlier trajectories, and finalizes the lineage:
its best Fox return reaches 3.84, and
its update-4600 checkpoint provides the strongest external results.
The same late-run wobble recurs after the anchor release, motivating
the w-run's anchor floor and gentler learning-rate re-heats. The w-run
repeats the fold-and-recovery pattern and reaches a best Fox return of
5.30, the series high.
Figure~\ref{fig:crossnet} places these results beside
the earlier flat and grid generations.

\subsection{External Evaluation}
\label{sec:eval}
External evaluation uses fixed deals and reports win rates separately
by role. The server supplies the rules judge and seats full-strength
Fox through its client pool. Search start and belief-search depth
remain at the settings described in the environment section. Auction
outcomes determine roles, so results cover both declaration and
defense.

The earlier flat-run results in Table~\ref{tab:evals} illustrate the
role asymmetry. Training beyond the BC prior preserved or improved
declarer performance, while defender performance remained near random.
Internal signed points can move differently because declarer losses
are doubled and the training mixture includes several opponent types.

\paragraph{Bid-plane consistency.}
Evaluation must provide the three most recent bids in the same
declarer-relative form used during training. Corpus fields
the bid fields use file order VH, MH, HH, whereas table
seats use HH, VH, MH. Record setup applies a circular shift of two
before writing bid planes; evaluation shims consume that seat order.
Earlier bid-free evaluation inserted zeros and changed the input
distribution of bid-trained policies.

\paragraph{Earlier validation experiments.}
A continuation run with a reduced anchor eventually exceeded its own
prior externally, but its measurements predate the repaired protocol.
Seeger exams, fixed-deal evaluation, and head-to-head replay now
provide complementary comparisons. A 300-update self-play smoke run
without prior or curriculum reduced entropy from $1.02$ to $0.09$
and value loss from $0.26$ to $0.17$, indicating learning but not
interesting policy strength. As in the Rummy predecessor, pool-side
improvement preceded held-out improvement by several updates, another
reason not to equate the two metrics.

\paragraph{Evaluation repairs.}
Three implementation mismatches initially compromised measurement.
First, the judge canonicalized hands but checked follow rules against
the original trump suit; it now uses the canonical game type. Second,
checkpoint loaders inferred architecture from stale metadata; current
loaders distinguish relational dimensions through a rounds key and
convolutional models through history-convolution keys. Third, training
and evaluation applied different history-padding conventions. On one
checkpoint this reduced measured declarer wins from $73.2\%$ to
$30.9\%$. A shared flag now controls both pipelines. Valid evaluation
requires the same observation construction, network inference, and
game-state semantics as training.

\begin{figure*}[t]
\centering
\includegraphics[width=\textwidth]{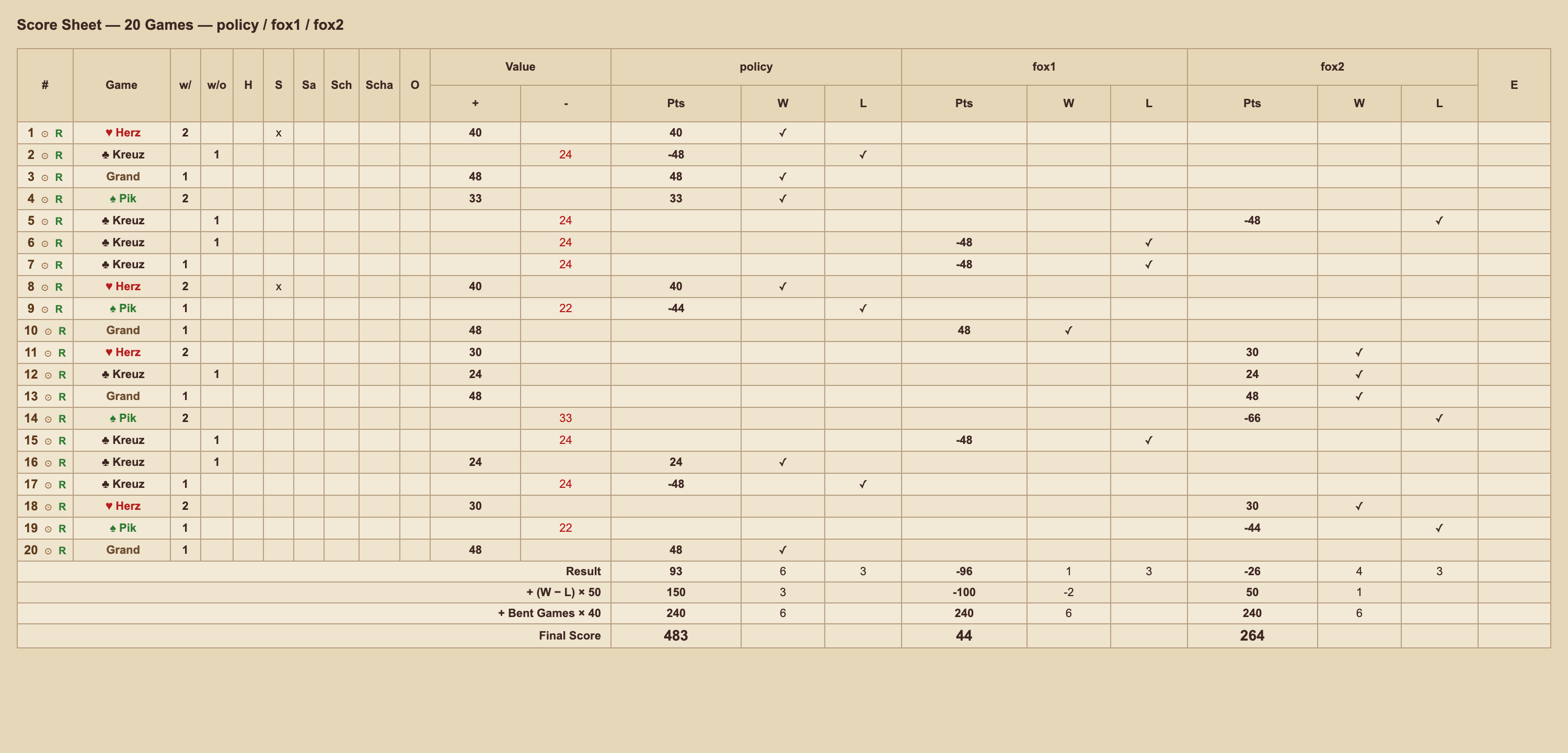}
\caption{Official score sheet with Seeger-Fabian evaluation of
games: a 20-game excerpt from t-run update 4200.}
\label{fig:sheet}
\end{figure*}

\begin{table}[t]
\begin{center}
\resizebox{\linewidth}{!}{%
\begin{tabular}{lccccc}
\toprule
system & declarer & defender & net pts & Seeger 1:2 & Seeger 2:1 \\
 & rate (\%) & rate (\%) & (heuristic) & (the 720) & (the 720) \\
\midrule
BC prior (the conv clone) & 73.2 & 12.7 & $-5.43$ & $+11{,}624$ & $+5{,}195$ \\
s-run $u{=}8400$ (the rel) & 62.6 & 8.9 & $-13.88$ & $+3{,}738$ & $+22{,}564$ \\
t-run $u{=}4200$ (the conv PPO) & 81.3 & 13.5 & $-1.23$ & $+14{,}243$ & $+16{,}551$ \\
u-run best-Foxret (the conv PPO) & 80.5 & 15.6 & $+0.28$ & \textbf{$+15{,}039$} & $+28{,}490$ \\
v-run $u{=}4600$ (the conv PPO) & \textbf{84.6} & \textbf{19.0} & \textbf{$+2.61$} & $+14{,}163$ & \textbf{$+30{,}309$} \\
Fox vs Fox (the calibration) & 75.0 & 25.0 & n/a & n/a & n/a \\
\bottomrule
\end{tabular}}
\end{center}
\caption{External comparison on fixed deals: 123 declarer and 237
defender games on the heuristic-Fox meter, and a 720-game paired
protocol against full-search Fox. The 2:1 Seeger entries for u and v
sum both policy seat columns (the paired protocol seats the policy
twice as defender). The BC-prior row predates the final
convention fixes; s/t/u/v rows use them. Fox-versus-Fox provides a
calibration row. Over both paired directions the v-run's aggregate
totals 44{,}472 versus the Fox's 43{,}779---the first aggregate
Seeger win over full-search Fox.}
\label{tab:calib}
\end{table}

Table~\ref{tab:calib} summarizes the current comparison. Both
convolutional runs improve over their external BC anchor, with t the
first trained policy to do so in both roles. The u-run's best-Fox
checkpoint turned the head-to-head points positive ($+0.28$ per game,
the first in the series); the v-run's update-4600 checkpoint extends
the lead to $+2.61$ per game with the series-best declarer and
defender rates, and its paired aggregate totals 44{,}472 versus the
Fox's 43{,}779---the first Seeger win over full-search Fox. Earlier
t-generation results already show that internal return and external
ranking can differ, so checkpoint selection uses the external
benchmark.

The full-strength calibration qualifies these gains. Fox itself wins
75.0\% of declarer games on the same 360 deals, versus 74.3\% for the
policy over the 230 declarer games of the paired protocol. Mean
declarer eyes in the calibration are 66.0. Thus the strongest policy
exceeds its teacher in the internal exam, turns the head-to-head
signed points per game positive, and wins the paired aggregate
Seeger, but full-strength declarer performance remains approximately
equal.

\section{Server Integration and Lessons Learned}
\label{sec:server}
The policy runs on the existing Skat server for both batch evaluation
and browser play. The browser communicates with the Python server on
port 9080 using \emph{skatserver-protocol}. AI processes connect
through a second WebSocket using \emph{clientpool-protocol}, which
the C++ \emph{clients} implement with libwebsockets.

Two integration paths reuse the server's auction and game selection:
\begin{itemize}
\item \textbf{Batch evaluation:} a pipe-shim process reads JSON moves
  on standard input and returns the selected card.
\item \textbf{Interactive play:} a client shim connects through
  \emph{clientpool-protocol}, presenting the policy as a native server
  opponent without special game logic.
\end{itemize}
In both cases, the network supplies only the policy's card decisions.
Batch evaluation emits the official score sheet with Seeger-Fabian
attribution (Figure~\ref{fig:sheet}), and interactive browser play
renders each move with the policy's probability distribution over
legal cards at the action head (Figure~\ref{fig:replay}).

\paragraph{Supported design choices.}
\begin{itemize}
\item Separate per-seat streams and terminal rewards are necessary for
  correct defender credit.
\item BC initialization supports architecture changes, while a
  scheduled KL anchor stabilizes early PPO. Frozen snapshots and
  exploiters maintain diverse opposition.
\item Direct history attention and consistent padding expose
  information that pooled history models failed to use.
\item Current runs use canonicalization; the retained augmentation is
  an alternative update-time transform. Both preserve the valid
  non-jack suit relabelings.
\item Evaluation must reproduce training's game type, padding, network
  architecture, and model loading.
\item Per-field-role running normalization tolerates changes in pool
  composition. Sampling, stored log-probabilities, and PPO ratios must
  use the same temperature.
\end{itemize}

\paragraph{Unsuccessful interventions.}
Outcome-only rewards without a baseline made deal luck dominate the
gradient. Entropy floors and Dirichlet noise did not prevent
deterministic collapse, and useful noise rates degraded an already
strong policy. Learned critics that tracked their own policy's return
reduced corrective advantages; current GAE therefore bounds the
bootstrap's influence. Finally, excessive Fox representation in
training increased noise without providing useful gradient. Fox works
better as a separate, capped opponent and evaluation benchmark.

\paragraph{Remaining limitations.}
Defender play remains substantially weaker than declarer play across
external evaluations. The successive run configurations also differ
in architecture, anchors, exploration, and league settings, so their
comparison does not isolate individual design contributions.

\section{Conclusion and Outlook}
We implemented a C++ PPO training and evaluation stack for Skat that
combines canonicalized observations, masked history, BC initialization,
league training, and fixed-deal external evaluation. Convolutional
policies initialized from cloned Fox policies produced the strongest
sustained improvement, whereas the relational lineage plateaued. The
best checkpoints improve over their BC anchors, and the strongest
checkpoint now outscores the Fox by $+2.61$ points per game in
fixed-deal evaluation and wins the paired aggregate Seeger against
full-search Fox, but the result depends on the setting: the
policy exceeds its teacher in the internal exam, while full-strength
calibration leaves declarer performance approximately equal. Defender
play remains the principal weakness.

Future work should compare the t and u. Extending the
learned policy to game selection and bidding would cover more of the
complete game. Policy skat putting is implemented but remains
unevaluated. A direct comparison with SkaRL, a recent Fox version,
and this paper's integrated player, including a Human-AI tournament,
is planned for early next year. As the policy training algorithm does
not know about the network structure nor the Skat specifics, one
avenue for future research is to apply the pool learning algorithms
to other incomplete-information card and board games.
\section*{Acknowledgements}
We thank Rainer G\"o\ss{}l and Hagen Raasch for discussions of this
work, and Nils Purschke for suggesting the application of PPO to Skat.

\bibliographystyle{plain}

\begin{thebibliography}{9}
\bibitem{schulman2017ppo}
J.~Schulman, F.~Wolski, P.~Dhariwal, A.~Radford, O.~Klimov.
Proximal policy optimization algorithms. arXiv:1707.06347, 2017.
\bibitem{vinyals2019alphastar}
O.~Vinyals et al. Grandmaster level in StarCraft II using multi-agent
reinforcement learning. \emph{Nature}, 575:350--354, 2019.
\bibitem{brown2019pluribus}
N.~Brown, T.~Sandholm. Superhuman AI for multiplayer poker.
\emph{Science}, 365:885--890, 2019.
\bibitem{li2020suphx}
J.~Li et al. Suphx: Mastering Mahjong with deep reinforcement
learning. arXiv:2003.13590, 2020.
\bibitem{skatrl}
N.~Purschke. SkaRL: applying PPO to Skat play. Personal
communication, 2026.
\bibitem{edelkamp2019socs}
S.~Edelkamp. Challenging Human Supremacy in Skat. SOCS 2019,
52--60, 2019.
\bibitem{edelkamp2020factor}
S.~Edelkamp. Dynamic Play via Suit Factorization Search in Skat.
KI 2020, 18--32, 2020.
\bibitem{long2010understanding}
J.~Long, N.~Sturtevant, M.~Buro, T.~Furtak.
Understanding the success of perfect information Monte Carlo sampling
in game tree search. AAAI 2010.
\bibitem{buro2009improving}
M.~Buro, J.~Long, T.~Furtak, N.~Sturtevant.
Improving state evaluation, inference, and search in trick-based card
games. IJCAI 2009.
\bibitem{furtak2013recursive}
T.~Furtak, M.~Buro.
Recursive Monte Carlo search for imperfect information games. CIG
2013.
\bibitem{kupferschmid2006skat}
S.~Kupferschmid and M.~Helmert. A Skat Player Based on Monte-Carlo
Simulation. Computers and Games, 135--147, 2006.
\bibitem{keller2008bidding}
T.~Keller and S.~Kupferschmid. Automatic Bidding for the Game of Skat.
KI 2008, 95--102, 2008.
\bibitem{lasker1931skat}
E.~Lasker. Das Skatspiel. A.~Scherl, Berlin, 1931.
\bibitem{schubert1922skat}
A.~Schubert. Die Kunst des Skatspiels: Ein Lehr- und
Nachschlagebuch. J.~J.~Weber, Leipzig, 1922.
\bibitem{goessl2018skatfuchs}
R.~G\"o\ss{}l. Der Skatfuchs: Gewinnen im Skatspiel mit
mathematischen Methoden. Selbstverlag, 2018.
\bibitem{solinas2019improving}
C.~Solinas, D.~Rebstock, M.~Buro.
Improving search with supervised learning in trick-based card games.
AAAI 2019, 1158--1165.
\bibitem{rebstock2019learning}
D.~Rebstock, C.~Solinas, M.~Buro.
Learning policies from human data for Skat. CoG 2019, 1--8.
\bibitem{solinas2026scaling}
C.~Solinas. Scaling tree search to domains with large belief states.
ISAIM 2026.
\bibitem{rebstock2024transformer}
D.~Rebstock, C.~Solinas, N.~R.~Sturtevant, M.~Buro.
Transformer based planning in the observation space with applications
to trick taking card games. CoRR abs/2404.13150, 2024.
\bibitem{solinas2023history}
C.~Solinas, D.~Rebstock, N.~R.~Sturtevant, M.~Buro.
History filtering in imperfect information games: algorithms and
complexity. NeurIPS 2023.
\bibitem{edelkamp2020belief}
S.~Edelkamp. Representing and Reducing Uncertainty for Enumerating
the Belief Space to Improve Endgame Play in Skat. ECAI 2020,
395--402, 2020.
\bibitem{edelkamp2021paranoia}
S.~Edelkamp. Knowledge-Based Paranoia Search. CoG 2021, 1--8, 2021.
\bibitem{edelkamp2022hope}
S.~Edelkamp. Improving Computer Play in Skat with Hope Cards.
CG 2022, 133--145, 2022.
\bibitem{edelkamp2024refined}
S.~Edelkamp. Could the Declarer Have Discarded It? Refined
Anticipation of Cards in Skat. KI 2024, 60--72, 2024.
\bibitem{edelkamp2025outer}
S.~Edelkamp. Outer-Learning Framework for Playing Multi-Player
Trick-Taking Card Games: A Case Study in Skat. arXiv:2512.15435, 2025.
\bibitem{edelkamp2026inner}
S.~Edelkamp. Inner-Learning: From Hand-Coded Beliefs to Declarative
Knowledge in Trick-Taking Games. arXiv:2610.38304, 2026.
\bibitem{silver2017alphazero}
D.~Silver et al. Mastering Chess and Shogi by Self-Play with a General
Reinforcement Learning Algorithm. CoRR abs/1712.01815, 2017.
\url{https://doi.org/10.48550/arXiv.1712.01815}.
\end{thebibliography}

\end{document}